\documentclass[cameraready]{Interspeech}
\usepackage{amsmath,amssymb,booktabs,graphicx}

\usepackage{booktabs}
\usepackage{multirow}
\usepackage{colortbl}

\definecolor{tabhead}{RGB}{228,236,244}   
\definecolor{rowshade}{RGB}{246,249,252}  
\definecolor{accent}{RGB}{0,84,128}       
\definecolor{metagray}{RGB}{96,96,96}     
\newcommand{\ci}[1]{{\scriptsize$\,\pm\,$#1}}                 
\newcommand{\best}[1]{\textcolor{accent}{\textbf{#1}}}        
\newcommand{\da}{\,\textcolor{metagray}{$\downarrow$}}        
\newcommand{\ua}{\,\textcolor{metagray}{$\uparrow$}}          

\title{DIALOG DeID: Role and Privacy Aware Transcription for Clinical Interviews Beyond WER}

\author[affiliation=1,correspondingauthor=true]{Guilherme C.}{Oliveira}
\author[affiliation=2,correspondingauthor=true]{Dominic}{Dwyer}
\author[affiliation=1]{Stephanie}{Fong}
\author[affiliation=3]{Leandro A.}{Passos}
\author[affiliation=1]{Dan}{Mo}
\author[affiliation=4]{Benjamin}{Dixon}
\author[affiliation=4]{Phillip}{Wolff}
\author[affiliation=5]{Scott W.}{Woods}
\author[affiliation=6]{Martha}{Shenton}
\author[affiliation=2]{Barnaby}{Nelson}
\renewcommand{\authorsep}{, \protect\\}
\author[affiliation=1,correspondingauthor=true]{Zongyuan}{Ge}

\address{
  $^1$Monash University, $^2$Centre for Youth Mental Health, University of Melbourne, \\$^3$S\~{a}o Paulo State University,
  $^4$Emory University, $^5$Yale University, $^6$Harvard Medical School
}

\email{dominic.dwyer@orygen.org.au, \{zongyuan.ge,guilherme.camargodeoliveira\}@monash.edu}

\begin{document}
\keywords{clinical speech, speech privacy, diarization, de-identification, PSYCHS}
\maketitle
\hypersetup{pdfauthor={Guilherme C. Oliveira, Dominic Dwyer, Stephanie Fong, Leandro A. Passos, Dan Mo, Benjamin Dixon, Phillip Wolff, Scott W. Woods, Martha Shenton, Barnaby Nelson, Zongyuan Ge},pdfsubject={Proceedings of Interspeech 2026, pp. 2002--2006, DOI: 10.21437/Interspeech.2026-1489}}
\AddToHookNext{shipout/foreground}{%
  \put(0,-\dimexpr\paperheight-16mm\relax){%
    \makebox[\paperwidth][c]{\footnotesize
      Published in \emph{Proceedings of Interspeech 2026}, pp. 2002--2006.
      \quad DOI: \href{https://doi.org/10.21437/Interspeech.2026-1489}{10.21437/Interspeech.2026-1489}}}%
}

\begin{abstract}
Clinical risk interviews depend on \emph{who said what} and on meaning-critical cues such as negation, modality/uncertainty, and time. We present DIALOG-DeID, a configurable pipeline for long-form clinical dialogue that integrates ASR, diarization, automatic role mapping (clinician vs.\ interviewee), and transcript de-identification within a unified segment representation. We propose an evaluation recipe beyond WER by combining (i) \emph{speaker-attributed WER} (sWER) to capture misattribution, and (ii) Qualifier/Temporal Preservation (QTP-F1), an auditable lexical cue metric targeting negation, modality/uncertainty, and temporal anchors. On PSYCHS-Bench, the best aggregate WER was 13.3$\pm$1.4 while role-attributed sWER remained 33.1$\pm$6.7; semantic audit found cue drops in 20--24\% of snippets and hard negation flips in 2--4\%, motivating meaning-aware evaluation for privacy-constrained clinical ASR. Code: \scalebox{0.985}[1]{\mbox{\url{https://github.com/GuiCamargoX/dialog-deid}.}}

\end{abstract}

\section{Introduction}
\label{s.intro}

With the growing integration of Natural Language Processing (NLP) in clinical care and research~\cite{wu2022survey}, accurate processing of \emph{dyadic health conversations} such as intake visits, structured assessments, telehealth encounters, and psychotherapy are crucial for documentation and downstream modeling tasks~\cite{yim2023acibench}. Mental health interviews are particularly sensitive to transcription quality~\cite{na2025surveylargelanguagemodels}, since subtle differences in wording, speaker role, and temporal qualifiers directly influence clinician ratings. 

Recent speech processing pipelines have demonstrated substantial progress in role-aware transcription~\cite{kim25k_interspeech}, telehealth automatic speech recognition (ASR) evaluations~\cite{wu25m_interspeech}, and prediction from ASR-derived signals and uncertainty~\cite{titeux25_interspeech,liu25l_interspeech}. Despite these advances, current evaluation practices remain dominated by word error rate (WER) and diarization error rate (DER)~\cite{ellis2025wer_unaware}, which do not quantify mismatches in clinical meaning. Infrequent errors in \emph{negation}, \emph{temporality}, \emph{certainty/hedging}, or \emph{attribution} can reverse clinical interpretation or misinterpret patient intent, even when overall WER appears low---a vulnerability amplified in clinical interviews with rapid turn taking, where short expressions (e.g., ``not'', ``maybe'', ``last week'') often carry critical meaning.

Mental health data also introduces stringent privacy constraints: clinical audio contains biometric identifiers and transcripts can include extensive personally identifiable information (PII), necessitating transcript de-identification (DeID) and careful governance. Prior efforts include DeID toolkits (e.g., Presidio)~\cite{microsoft_presidio}, audio-to-text redaction pipelines~\cite{cohn2019audio_deid}, dataset-level PII handling during collection~\cite{sheikh25_interspeech}, and acoustic anonymization~\cite{franzreb25_interspeech}. Despite strong standalone tools, there is limited standardization in how diarization, role attribution, DeID, and meaning-critical evaluation are integrated and audited in Institutional Review Board (IRB)-governed clinical dialogue workflows.

To address these evaluation and privacy challenges, we ground our analysis in semi-structured psychiatric interviews using the Positive SYmptoms and Diagnostic Criteria for the CAARMS Harmonized with the SIPS (PSYCHS) questionnaire ~\cite{woods2024development,miller1999symptom} for clinical high risk for psychosis assessment. This setting provides a stringent test case because symptom ratings depend directly on precise wording and correct speaker attribution. Prior work often relied on manual or manually corrected transcripts~\cite{bedi2015predicting,chen2025llm_chr,fong2026chirpesteprealworldclinical}, implicitly assuming high fidelity to meaning and speaker role. When this step is automated, even rare ASR errors in negation, temporality, certainty/hedging, or attribution can change symptom interpretation and scoring.

This work makes three main contributions by \textbf{(i)} an evaluation recipe that complements WER/DER with speaker-attributed WER (sWER; permutation-invariant stream alignment) and an auditable cue metric, Qualifier/Temporal Preservation F1 (QTP-F1), used to triage clinically consequential distortions; \textbf{(ii)} DIALOG-DeID, a modular pipeline combining ASR, diarization, LLM role mapping, and automated PII/PHI de-identification to produce role-labeled, de-identified transcripts with auditable attribution and privacy outputs; and \textbf{(iii)} evaluation on PSYCHS with cross-domain validation on AMI, showing similar WER can mask large differences in attribution-correct fidelity and cue retention, including speed--stability trade-offs under time-compression.

\section{DIALOG-DeID}
\label{s.methods}

\begin{figure*}[!htp]
    \centering
    \includegraphics[scale=0.23]{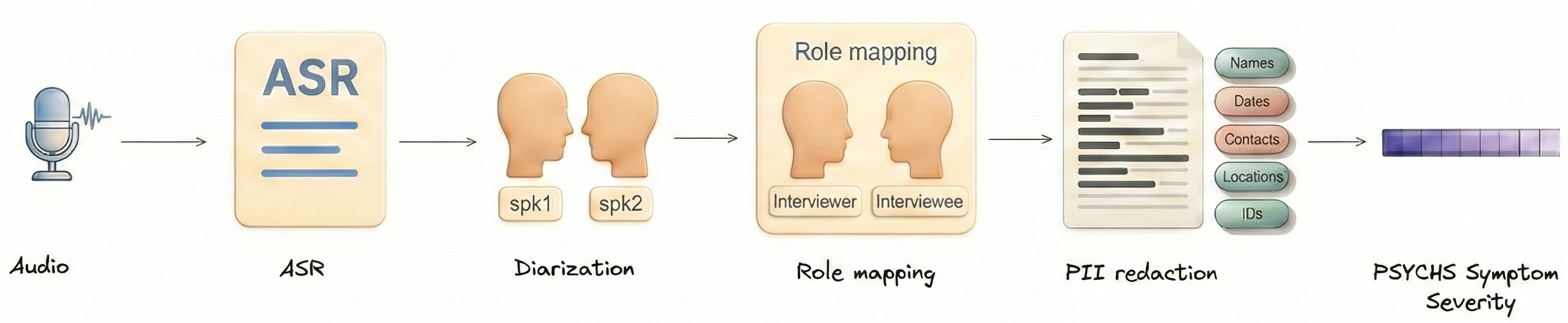}
    \caption{DIALOG-DeID: \emph{time-accurate ASR with diarization} (e.g., WhisperX + pyannote) $\rightarrow$ \emph{text PII redaction} (e.g., Presidio + alignment) $\rightarrow$ \emph{downstream scoring} (e.g., PSYCHS positive-symptom severity). Stages are configurable so ASR, diarization, mapping, and DeID backends can be swapped without changing downstream code.}
    \label{fig:pipeline}
\end{figure*}

The DIALOG-DeID pipeline (Figure~\ref{fig:pipeline}) consists of i) ASR with diarization; ii) text PII redaction; iii) downstream scoring.

\subsection{Modular architecture}
DIALOG-DeID is a modular pipeline for long-form dialogues that operates on a sequence of segments containing timestamps, text, speaker ID, role labels, and PII tags, which are passed through an ordered set of configurable processors that each select a concrete backend via a unified interface (Figure~\ref{fig:pipeline}). We instantiate processors for time-accurate ASR (audio to timestamped words), diarization (speaker turns), role mapping (e.g., clinician vs.\ interviewee), text de-identification (detecting and redacting PII spans), and optional downstream modeling (e.g., PSYCHS severity regression). Because backends can be swapped per processor through configuration (e.g., WhisperX/Amazon/Azure for ASR; pyannote for diarization; Presidio NER or LLM span extraction for DeID; LLM- or rule-based role mapping), all experimental conditions are expressed as backend substitutions without changing downstream code.

\subsection{ASR, diarization, and speaker/role mapping}
We support multiple ASR backends behind a shared interface: \textbf{WhisperX}, \textbf{Amazon Transcribe}, \textbf{Azure Speech-to-Text}, and \textbf{Google Speech-to-Text (long-form)}. WhisperX\footnote{\url{https://github.com/m-bain/whisperX}} provides word-level timestamps via VAD and forced alignment \cite{bain2023whisperx}. WhisperX can be paired with pyannote.audio diarization\footnote{\url{https://github.com/pyannote/pyannote-audio}} \cite{bredin2020pyannote}; for cloud providers, we ingest available timing outputs into the same segment representation.

When diarization is not provided by the backend, we run \textbf{pyannote.audio} \cite{bredin2020pyannote} and align turns to ASR tokens by timestamp overlap. For multi-speaker validation, we map diarized speaker labels to reference speaker IDs using maximum time-overlap matching (Hungarian assignment) per session; this mapping is used only for attribution metrics.

For clinical interviews, we additionally map speakers to coarse roles (clinician vs.\ interviewee) using a prompt-based LLM classifier applied to speaker-attributed segments. We aggregate each diarized speaker's text within a session and apply a fixed prompt template (constraining outputs to the two-role label set) following standard prompt-based learning/template practice \cite{liu2022pretrain,bach2022promptsource}.

To test temporal robustness and efficiency, we run each ASR model $m$ on the original audio at $1.0{\times}$ playback and treat the output as a \emph{model-specific reference}. We then create pitch-preserving time-compressed versions (e.g.,$1.5{\times}$), run the same model without re-tuning, and measure 1$\times$-relative word error rate,
\[
\text{WER}_{\text{rel}}(s) = \text{WER}\big(\text{ASR}_m(1.0{\times}), \text{ASR}_m(s{\times})\big),
\]
alongside real-time factor (RTF).

\subsection{PII detection and redaction}
\begin{figure}[htp]
    \centering
    \includegraphics[scale=0.55]{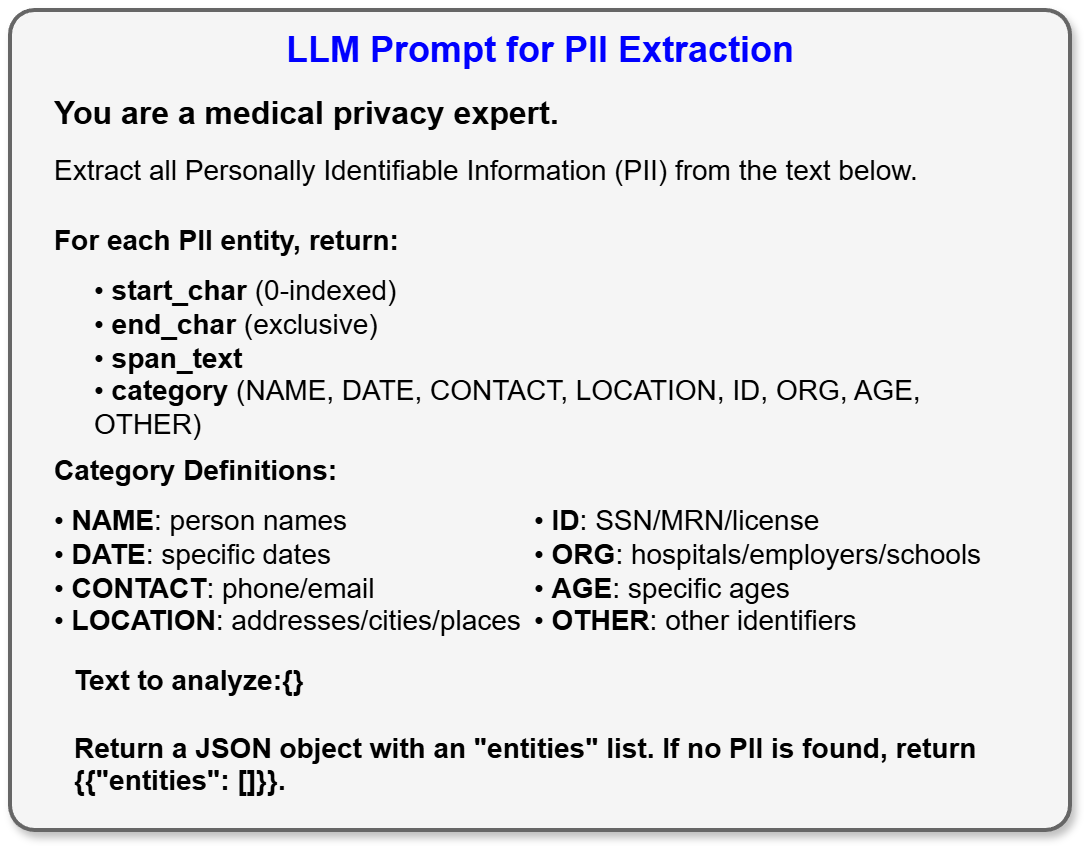}
    \caption{LLM prompt for HIPAA-style PII span extraction in DIALOG-DeID.}
    \label{fig.prompt}
\end{figure}

Text DeID uses interchangeable backends under a HIPAA-like label space \cite{hhsHipaaDeid}: (i) Microsoft Presidio NER \cite{kotevski2022presidio}; (ii) LLM span extraction; and (iii) an optional cloud PII API backend. For the LLM backend, we use a prompt template adapted from prior LLM de-identification work \cite{dai2025llmdeid} that specifies the label schema and requires \emph{JSON} output of span offsets and labels (Figure~\ref{fig.prompt}). For evaluation, we apply the same deterministic post-processing policy to both gold labels and predictions to retain only ``identifying information'' spans under our schema and drop non-identifying mentions; retained spans are replaced with placeholders (e.g., \texttt{[NAME]}, \texttt{[DATE]}) while preserving turn boundaries and tags, and we report span-level precision/recall and micro-F1 after this filter.

\subsection{PSYCHS positive symptom severity scoring}
\label{s:psychs_score}
Using de-identified, role-labelled transcripts, we estimate a continuous PSYCHS-aligned composite positive-symptom severity score with an interpretable feature set. For each session, we extract four features: (1) normalized word count, and densities of (2) negation cues, (3) hedging/modality cues, and (4) distress cues, computed as the percentage of tokens matching fixed lexicons (e.g., \emph{no/not/never}, \emph{maybe/possibly/I think}, \emph{anxious/scared/worried}). We fit a ridge regressor on these features and evaluate with leave-one-session-out (LOSO) cross-validation to produce one out-of-fold prediction per session and avoid leakage.

\section{Experimental setup}
\label{s.exp}

Two datasets were used in this study:

\textbf{PSYCHS-Bench}: We use semi structured psychiatric interviews from AMP SCZ\footnote{\url{https://www.ampscz.org/}}, sampling 25 English language sessions with 10 minute excerpts. Gold transcripts are produced by the service TranscribeMe using human transcribers. Data are access controlled through the NIMH Data Archive.

\textbf{AMI Meeting Corpus}\footnote{\url{https://huggingface.co/datasets/edinburghcstr/ami}}: a public, multi-party meeting benchmark with fragmented turns and overlapping speech, used as an overlap-rich attribution stress test because PSYCHS is access controlled. We use the Hugging Face AMI (Kaldi) release, which provides transcripts, timestamps, and reference \texttt{speaker\_id} under close-talking (\texttt{ihm}) and far-field (\texttt{sdm}) conditions. For a fixed 5:00--15:00 window, we reconstruct a timeline-preserving mixture waveform by placing each segment at its true offset and mixing overlaps. To control compute and API cost, we evaluate this window on 16 test meetings for \texttt{ihm}; for \texttt{sdm}, we run the same protocol on an anchor subset of 5 meetings and report paired SDM--IHM comparisons.

\subsection{System variants and ablations}
We evaluate \textbf{ASR-only} and \textbf{ASR + diarization}. ASR-only reports standard transcription quality on the pooled transcript (WER), while ASR + diarization aligns diarization turns to ASR segments by timestamp overlap to enable speaker/role-conditioned evaluation (sWER, QTP-F1, and DER). Within each configuration, we swap ASR backends while holding other modules fixed. Unless otherwise stated, cross-backend comparisons fix diarization to \textbf{pyannote} and text DeID to \textbf{Presidio}.

\subsection{Metric correlations and semantic audit}
We descriptively assess whether standard ASR accuracy captures cue-sensitive quality by correlating WER, sWER, and QTP-F1 on PSYCHS-Bench across all session$\times$system pairs (Spearman $\rho$, Pearson $r$), treating these correlations as exploratory because sessions repeat across systems. We also run an extended audit on up to 50 cue-bearing snippets from 25 sessions (negation, temporal, modality): per session, we select up to one snippet with an automatically detected cue drop (``risky'') and one without (control), where a cue drop is defined as a reference cue token missing from the time-aligned ASR window. We record cue drops and \emph{hard meaning flips} (dropping \textit{not}/\textit{never}/\textit{don't}/\textit{didn't}).

\section{Metrics}

\subsection{ASR, diarization, and role attribution}
We report word error rate (WER; computed after removing filled pauses) and diarization error rate (DER). To quantify attribution-correct transcription quality, we additionally report an established sWER under permutation-invariant stream alignment. For each session, let $S$ denote the set of reference streams and $\hat{S}$ the set of predicted streams (speaker streams on AMI and role streams on PSYCHS). Let $T^{s}$ be the reference transcript for stream $s\in S$ and $\hat{T}^{\hat{s}}$ the predicted transcript for $\hat{s}\in\hat{S}$. We compute a time-overlap matrix between reference and predicted streams by summing overlap between their time-stamped segments or words, then use the Hungarian algorithm to find a one-to-one assignment $\pi:S\rightarrow\hat{S}$ that maximizes total overlap. We report
\[
\mathrm{sWER}=\frac{1}{|S|}\sum_{s\in S}\mathrm{WER}\bigl(T^{s},\,\hat{T}^{\pi(s)}\bigr),
\]
using the same text normalization as WER.

\subsection{Decision-critical meaning preservation}
We measure preservation of meaning-critical lexical cues (negation, modality/conviction, temporal anchors) using trigger lists, reflecting clinical NLP work on negation and contextual status such as NegEx and ConText~\cite{chapman2001negex,harkema2009context}. We report \emph{Qualifier/Temporal Preservation F1} (QTP-F1) as a lightweight \emph{monitoring} metric: for each stream we check whether cue \emph{types} present in the reference are also present in the corresponding predicted stream, and then average across stream.

Let $V$ be the union of all trigger types. For stream $s\in S$, let $R_s\subseteq V$ be the set of trigger types found in $T^{s}$ and $H_s\subseteq V$ the set found in $\hat{T}^{\pi(s)}$, using case-insensitive matching after normalization; multiword triggers are matched as exact phrases. We define
\begin{equation}
\mathrm{QTP}_s=
\begin{cases}
1, & R_s=\emptyset \ \wedge\ H_s=\emptyset,\\
0, & R_s=\emptyset \ \wedge\ H_s\neq\emptyset,\\
\frac{2|R_s\cap H_s|}{|R_s|+|H_s|}, & \text{otherwise},
\end{cases}
\end{equation}
and report
\[
\mathrm{QTP\text{-}F1}=\frac{1}{|S|}\sum_{s\in S}\mathrm{QTP}_s.
\]
QTP-F1 is a lexical cue-preservation proxy, not a semantic-equivalence metric, and does not model cue scope, paraphrase, or clinical interpretation.\footnote{Triggers:
negation \{\texttt{no, not, never, none, nothing, nowhere, neither, without, cannot, can't, don't, doesn't, didn't, isn't, aren't, wasn't, weren't, won't, wouldn't, shouldn't, couldn't, hasn't, haven't, hadn't}\};
modality/conviction \{\texttt{maybe, probably, possibly, definitely, certainly, unsure, sure, i think, i guess, i feel like, kind of, sort of, almost, likely, unlikely, seems, seems like}\};
temporal \{\texttt{today, yesterday, tomorrow, tonight, now, recently, lately, currently, earlier, later, last week, last month, last year, past week, past month, past year, for months, for years, in weeks, in months}\}.}

\begin{table*}[h]
\centering
\caption{ASR backends paired with fixed diarization (pyannote). Values are 95\% CIs. \best{Bold} indicates the lowest sWER within each dataset block; $\star$ indicates the lowest WER when it differs from the sWER-best system.}
\label{tab:asr_pyannote_psychs_ami}
\setlength{\tabcolsep}{3pt}
\renewcommand{\arraystretch}{1.05}
\begin{tabular}{@{}l ccc ccc ccc@{}}
\toprule
\rowcolor{tabhead}
& \multicolumn{3}{c}{\textbf{PSYCHS-Bench}} & \multicolumn{3}{c}{\textbf{AMI-IHM}} & \multicolumn{3}{c}{\textbf{AMI-SDM}} \\
\cmidrule(lr){2-4} \cmidrule(lr){5-7} \cmidrule(lr){8-10}
\rowcolor{tabhead}
\textbf{ASR (+pyannote)} &
\textbf{WER}\da & \textbf{sWER}\da & \textbf{QTP-F1}$_{\text{spk}}$\ua &
\textbf{WER}\da & \textbf{sWER}\da & \textbf{QTP-F1}$_{\text{spk}}$\ua &
\textbf{WER}\da & \textbf{sWER}\da & \textbf{QTP-F1}$_{\text{spk}}$\ua \\
\midrule
Azure STT         & 19.0\ci{1.7} & 44.7\ci{5.7} & 0.84\ci{0.05}
                  & 27.5\ci{3.8} & 52.5\ci{6.5} & 0.72\ci{0.07}
                  & 44.0\ci{4.5} & 62.5\ci{6.5} & 0.64\ci{0.10} \\
\rowcolor{rowshade}
Amazon Transcribe & 13.3\ci{1.4} & \best{33.1\ci{6.7}} & 0.88\ci{0.05}
                  & 22.7\ci{2.9} & \best{44.8\ci{5.7}} & 0.76\ci{0.07}
                  & \best{37.8\ci{3.0}}$^{\star}$ & 53.1\ci{5.5} & 0.73\ci{0.05} \\
Google STT (long) & 27.1\ci{2.4} & 47.6\ci{5.1} & 0.83\ci{0.05}
                  & 28.6\ci{3.7} & 53.3\ci{5.2} & 0.74\ci{0.07}
                  & 49.7\ci{2.2} & 65.3\ci{5.0} & 0.68\ci{0.11} \\
\rowcolor{rowshade}
WhisperX          & 17.4\ci{1.5} & 36.9\ci{7.5} & 0.86\ci{0.07}
                  & 25.8\ci{3.2} & 46.0\ci{6.8} & 0.76\ci{0.05}
                  & 38.9\ci{3.8} & \best{52.6\ci{6.4}} & 0.73\ci{0.08} \\
\bottomrule
\end{tabular}
\end{table*}

\begin{table}[t]
\centering
\caption{Time-compression robustness at 1.5$\times$: real-time factor (RTF) and 1$\times$-relative transcript drift $\mathrm{WER}_{\mathrm{rel}}(1.5\times)$.}
\label{tab:speed_compact}
\setlength{\tabcolsep}{4pt}
\renewcommand{\arraystretch}{1.05}
\begin{tabular}{@{}lcc@{}}
\toprule
\rowcolor{tabhead}
\textbf{Backend} & \textbf{RTF@1.5$\times$}\da & $\mathbf{WER}_{\mathbf{rel}}(1.5\times)$\da \\
\midrule
WhisperX & \best{0.06} & 20.00 \\
Amazon Transcribe & 0.18 & \best{12.29} \\
Azure Speech-to-Text & 0.29 & 29.31 \\
Google STT (long) & 0.39 & 26.32 \\
\bottomrule
\end{tabular}
\end{table}

\subsection{Privacy and clinical utility (feasibility)}
 
For DeID, we report span-level F1 when PHI labels are available; raw audio is handled under IRB controls. Clinical utility is evaluated on de-identified, role-labeled transcripts by regressing clinician-rated PSYCHS composite scores on an 11-session subset using LOSO, reporting RMSE, CCC, and Spearman's $\rho$.

\section{Results}
\label{s.results}

Table~\ref{tab:asr_pyannote_psychs_ami} compares fixed-diarization (pyannote) pipelines on PSYCHS-Bench and AMI (IHM/SDM). On PSYCHS, attribution-aware evaluation exposes large gaps between aggregate transcription quality and attribution-correct fidelity: Amazon attains the best WER (13.3$\pm$1.4) and also the best role-attributed sWER (33.1$\pm$6.7), while other backends show similar-order WER but much higher sWER (e.g., Azure 19.0$\pm$1.7 WER vs.\ 44.7$\pm$5.7 sWER). Across $n=57$ session$\times$system pairs (Table~\ref{tab:metric_coupling}), WER and sWER are moderately correlated ($\rho=0.55$), but cue preservation (QTP-F1$_{\text{role}}$) is weakly related to WER ($\rho=-0.24$) and near-uncorrelated with sWER ($\rho=0.08$), indicating complementary error modes. Diarization further inflates attribution error (e.g., WhisperX+pyannote DER=19.55\%), and the attribution penalty (sWER$-$WER) varies widely across systems.

We audit semantic fragility on Amazon and WhisperX (Table~\ref{tab:meaning_flip_audit_extended}) using 50 cue-bearing, time-aligned snippets ($\pm1.5$s); cue drops occur in 20.0\% (Amazon) and 24.0\% (WhisperX), and hard negation flips (\textit{not}/\textit{never}/\textit{don't}/\textit{didn't} dropped) in 2.0\% vs.\ 4.0\%. Controls are no-drop by definition (0/25 drops).

On AMI (5:00--15:00 windows), speaker-attributed sWER and QTP-F1$_{\text{spk}}$ show expected degradation under SDM relative to IHM (Table~\ref{tab:asr_pyannote_psychs_ami}). For text de-identification under a narrowed ``identifying-only'' policy, Presidio and AWS-PII achieve high precision and strong F1, while the LLM-based backend is recall-limited for dates/locations (Table~\ref{tab:text-deid}). Finally, pitch-preserving time compression highlights speed--stability trade-offs (Table~\ref{tab:speed_compact}); WhisperX is fastest (RTF 0.06) but drifts more than Amazon (WER$_{\text{rel}}$ 20.0 vs.\ 12.29). On the 11-session subset with clinician PSYCHS composite scores, a lexical-cue ridge regressor on de-identified, role-labeled transcripts achieves feasibility-level agreement under LOSO (\textbf{RMSE=3.84, CCC=0.44, Spearman's $\boldsymbol{\rho}$=0.53}).

\begin{table}[t]
\centering
\caption{Correlations among WER, sWER, and QTP-F1$_{\text{role}}$ on PSYCHS-Bench ($n=57$). (QTP$\uparrow$, WER/sWER$\downarrow$).}
\label{tab:metric_coupling}
\setlength{\tabcolsep}{6pt}
\renewcommand{\arraystretch}{1.05}
\begin{tabular}{@{}lcc@{}}
\toprule
\rowcolor{tabhead}
\textbf{Pair} & \textbf{Spearman $\rho$} & \textbf{Pearson $r$} \\
\midrule
WER vs.\ sWER & +0.55 & +0.48 \\
WER vs.\ QTP-F1$_{\text{role}}$ & $-$0.24 & $-$0.19 \\
sWER vs.\ QTP-F1$_{\text{role}}$ & +0.08 & +0.12 \\
\bottomrule
\end{tabular}
\end{table}

\begin{table}[t]
\centering
\caption{Extended meaning-critical audit on PSYCHS-Bench (50 snippets; 25/25 sessions).}
\label{tab:meaning_flip_audit_extended}
\setlength{\tabcolsep}{6pt}
\renewcommand{\arraystretch}{1.05}
\begin{tabular}{@{}lcc@{}}
\toprule
\rowcolor{tabhead}
\textbf{System} & \textbf{Cue drops}\da & \textbf{Hard meaning flips}\da \\
\midrule
Amazon Transcribe & 10/50 (20.0\%) & 1/50 (2.0\%) \\
WhisperX       & 12/50 (24.0\%) & 2/50 (4.0\%) \\
\bottomrule
\end{tabular}
\end{table}

\begin{table}[t]
  \centering
  \caption{Text de-identification per-category on PSYCHS-Bench; \texttt{gpt-oss-120b} is the LLM backend.}
  \label{tab:text-deid}
  \setlength{\tabcolsep}{4pt}
  \renewcommand{\arraystretch}{1.05}
  \begin{tabular}{@{}lccc@{}}
    \toprule
    \rowcolor{tabhead}
    \textbf{Category (F1\ua)} & \textbf{Presidio} & \textbf{\texttt{AWS-PII}} & \textbf{LLM} \\
    \midrule
    Names     & \best{88.0\%} & 85.9\% & 69.6\% \\
    Dates     & \best{96.6\%} & 83.3\% & 52.6\% \\
    Locations & \best{80.0\%} & 66.7\% & 28.6\% \\
    \bottomrule
  \end{tabular}
\end{table}

\section{Discussion and conclusion}
\label{s.disc}

Aggregate transcription metrics can hide clinically important failures in long-form health conversations, where both \emph{who said what} and \emph{meaning-critical cues} matter. On PSYCHS-Bench, role-attributed sWER is much higher than WER across backends, the attribution penalty (sWER$-$WER) varies widely, and cue preservation is poorly predicted by standard accuracy---indicating complementary error modes. Diarization remains a key bottleneck: ``getting the words right'' is insufficient when interpretation depends on attribution and qualifiers like negation and modality.

A modest-cost extended audit makes rare-but-important behaviors visible: cue drops were common (20--24\%) and \emph{hard meaning flips} rare but non-zero (2--4\%). On AMI, we see condition-sensitive degradation (SDM vs.\ IHM), and time-compression exposes runtime--drift trade-offs as an operational feasibility check.

Under an ``identifying-only'' labeling policy, Presidio remains competitive---slightly best on micro F1 via higher recall while maintaining high precision---making it a practical default, with targeted pattern augmentation when recall is critical. De-identified, role-labeled transcripts still support feasibility-level PSYCHS-aligned scoring, suggesting privacy-preserving processing can retain clinically relevant signal when attribution-aware fidelity and cue monitoring are treated as first-class. Limitations include the small clinical evaluation, lack of acoustic anonymization, no isolated DER or role-mapper decomposition, and the intentionally lexical nature of QTP-F1. Future work should add speaker-level audio privacy, richer semantic fidelity checks, and robustness under overlap and far-field conditions.

\section{Acknowledgements}
We thank the Accelerating Medicines Partnership\textsuperscript{\textregistered} Program for Schizophrenia (AMP\textsuperscript{\textregistered} SCZ) for providing access to the clinical interview data. This work was supported by the Medical Research Future Fund and National Critical Research Infrastructure (NCRI) grants NCRI000033 and NCRI000211. Dominic Dwyer was supported by a National Health and Medical Research Council (NHMRC) Emerging Leadership Level 2 Fellowship (\#2034943), and Leandro Passos acknowledges support from FAPESP grant 2025/13172-1.

\section{Generative AI Use Disclosure}
ChatGPT and GitHub Copilot were used to assist with code debugging and language editing. All outputs were manually reviewed and verified by the authors.

\bibliographystyle{IEEEtran}
\bibliography{mybib}

\end{document}